\documentclass[10pt,twocolumn,letterpaper]{article}

\usepackage[pagenumbers]{cvpr}     

\usepackage{algorithm}
\usepackage{algorithmic}

\usepackage{algorithm}
\usepackage{algorithmic}
\usepackage{bm}
\usepackage{booktabs}
\usepackage{amsmath}
\usepackage{amssymb}
\usepackage{graphicx}
\usepackage{mathtools}
\usepackage{multirow}
\usepackage{hhline}
\usepackage{pifont} 
\usepackage[table]{xcolor}
\definecolor{bestblue}{RGB}{205,227,255}
\definecolor{secondblue}{RGB}{238,246,255}
\definecolor{abred1}{RGB}{252,218,218}   
\definecolor{abred2}{RGB}{253,229,229}  
\definecolor{abred3}{RGB}{254,238,238}   
\definecolor{abred4}{RGB}{255,245,245}   
\definecolor{abred5}{RGB}{255,251,251}  
\definecolor{compCol}{RGB}{236,247,239}
\definecolor{missCol}{RGB}{244,250,241}
\definecolor{mismatchCol}{RGB}{254,235,230}
\definecolor{overallCol}{RGB}{240,242,247}
\usepackage{comment}

\definecolor{cvprblue}{rgb}{0.21,0.49,0.74}
\usepackage[pagebackref,breaklinks,colorlinks,allcolors=cvprblue]{hyperref}

\def\confName{CVPR}
\def\confYear{2027}

\title{CIPAIR: Toward Simple, Robust, and Efficient Any-to-Any Multimodal Object Re-Identification}

\author{
Chengbo Huang, Jun-Jie Huang\thanks{Corresponding author.}, Tianrui Liu, Jianxin Si,
Xingchen Hu, Yuanxi Peng, Xinwang Liu\\[3pt]
{\normalsize College of Computer Science and Technology, National University of Defense Technology}\\
{\small\ttfamily \{chengbohuang, jjhuang\}@nudt.edu.cn}
}

\begin{document}
\maketitle

\begin{abstract}
Multimodal object Re-identification (ReID) integrates complementary cues from multiple sensing modalities, whereas objects may have different modality compositions, making arbitrary retrieval challenging. Existing methods primarily optimize matching when query and gallery share the same modality composition, while strong cross-modal alignment for divergent configurations can weaken the complementary cues essential for discriminative fusion. This exposes a trade-off between modality complementarity and cross-modal identity consistency. In this work, we propose Congruent--Incongruent Partitioning and Alignment for Identity Retrieval (CIPAIR), a unified framework for Any-to-Any multimodal ReID. Rather than enforcing strict feature decoupling, CIPAIR partitions identity representations according to the distinct priorities of congruent fusion and incongruent matching. We optimize these representations at three scales: globally, identity-centroid alignment encourages cross-modal consistency without directly constraining sample-level variation; locally, differential aggregation emphasizes fine-grained discriminative cues; semantically, shared-space text guidance regularizes cross-modal identity representations during training, with no text required at inference. Experiments on four benchmarks show that CIPAIR surpasses the strongest evaluated prior methods in overall performance by an average of 4.9\% mAP and 4.6\% Rank-1, with particularly consistent improvements under modality-incongruent retrieval.
\end{abstract}

\begin{figure}[t]
    \centering
    \includegraphics[width=0.45 \textwidth]{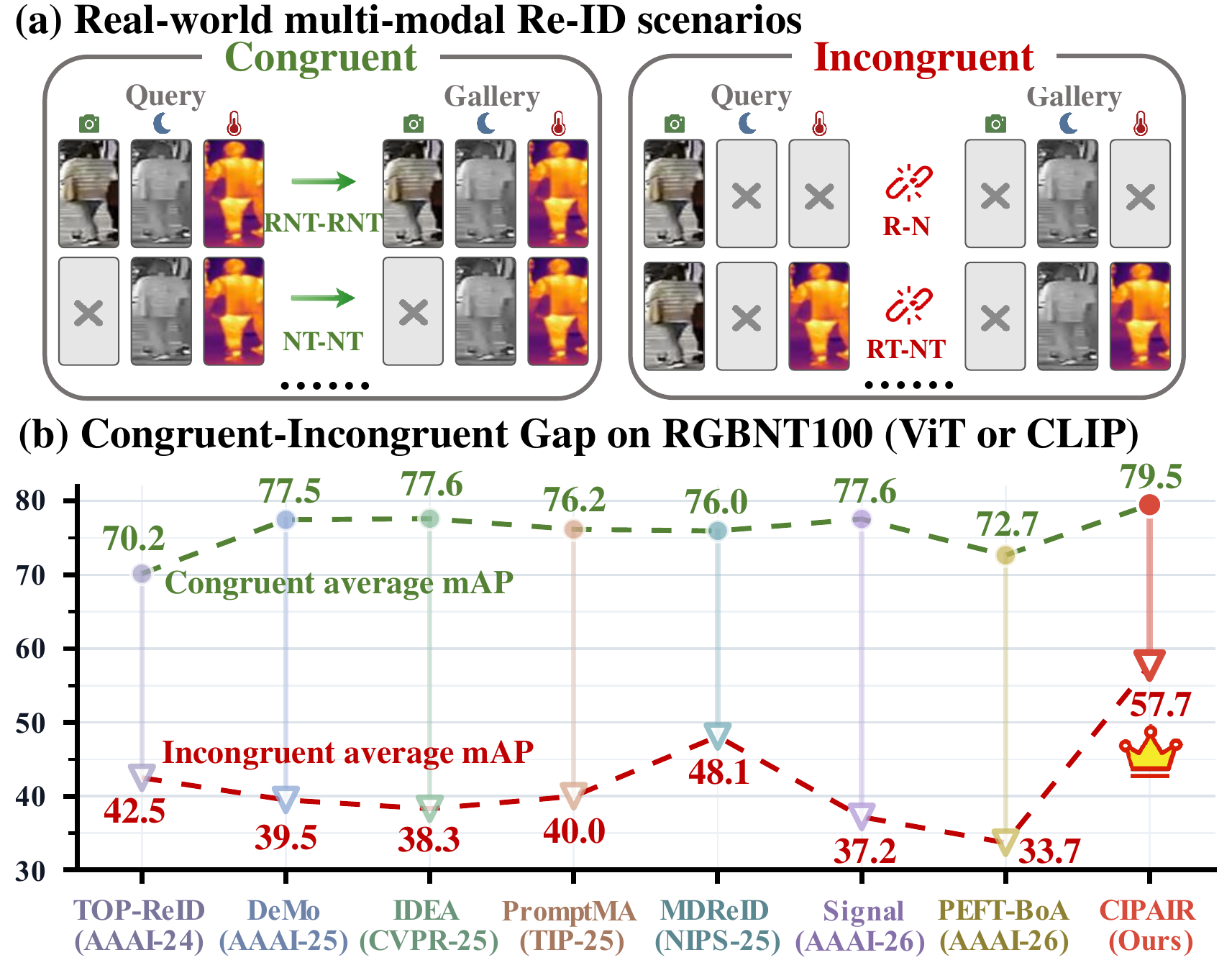}
    \caption{
    Performance gap between congruent and incongruent retrieval on RGBNT100.
    Existing methods achieve competitive mAP in congruent modality settings but suffer severe degradation in incongruent ones, motivating us for explicit representation partitioning.
    }
    \label{fig:1}
\end{figure}

\section{Introduction}

Multimodal object re-identification (ReID)~\cite{li2020multi, zheng2021robust, wang2022interact, ye2025transformer,wang2024top,Wang2024DeMoDF,wang2025idea} aims to retrieve the same identity across non-overlapping cameras by matching a query against a gallery, leveraging heterogeneous sensing modalities including visible RGB, near-infrared (NIR), and thermal-infrared (TIR).
By fusing complementary cues, multimodal ReID offers superior performance over single modality based approach under adverse conditions such as low-light, glare, and haze.
Yet, real-world deployment rarely guarantees complete modality observations~\cite{zheng2023dynamic,Xi2025MissReIDDR,jiang2025laboratory,huang2026modalmultimodalobjectreid}: sensor failures, environmental interference, asynchronous device configurations frequently leave query and gallery samples with arbitrarily inconsistent modality configurations.
To formalize this variability, existing works typically categorize them into three scenarios: \textit{complete retrieval} where all modalities are available, \textit{missing retrieval} where the same modality subset is absent from both query and gallery, and \textit{mismatch retrieval} where query and gallery possess divergent modality configurations.
Together they define Any-to-Any multimodal ReID~\cite{feng2026mdreid}, where matching must remain reliable under any query and gallery modality combination.

\begin{figure}[t]
    \centering
    \includegraphics[width=0.42\textwidth]{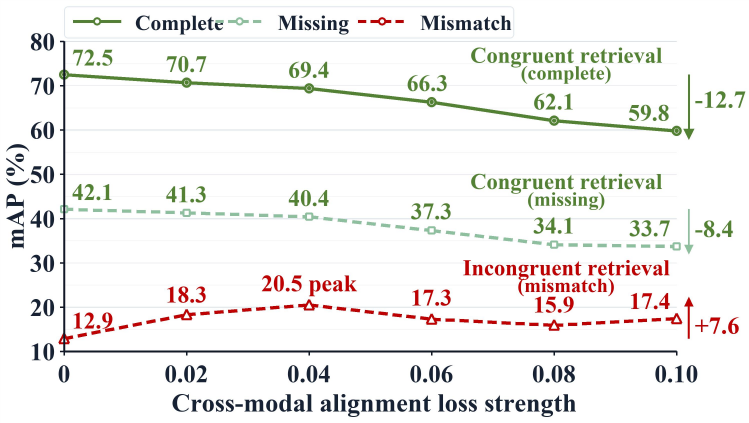}
    \caption{
    Effects of cross-modal alignment strength on RGBNT201 with CLIP backbone. Top: Congruent retrieval (complete/missing) declines as alignment becomes stronger. Bottom: Incongruent retrieval (mismatch) improves within a narrow range before plateauing. The observed trade-off under this alignment objective motivates differentiated representation learning.
    }
    \label{fig:sacrifice-curve}
\end{figure}

Existing methods can be broadly categorized into fusion-oriented and modality-decoupling approaches.
Fusion-oriented methods such as IDEA~\cite{wang2025idea} and Signal~\cite{liu2026signal} enhance representation learning through semantic guidance, selective interaction, or local aggregation.
They excel at exploiting complementary cues when query and gallery share the same modality composition, yet struggle to align representations when the two sides possess divergent modality configurations.
MDReID~\cite{feng2026mdreid} extends retrieval to Any-to-Any configurations by explicitly decoupling modality-shared and modality-specific features through representation orthogonality and knowledge discrepancy objectives. However, enforcing a strict separation may also restrict discriminative cues useful to both components. This motivates \emph{representation partitioning by retrieval objectives rather than enforced feature decoupling}, so that cross-modal consistency need not come at the expense of useful modality-dependent information.

We argue that, beyond which modalities are available, whether query and gallery share the same modality composition changes the relative importance of fusion and cross-modal consistency.
From this viewpoint, complete and missing settings both constitute \textbf{congruent retrieval}, where query and gallery share the same modality set and thus benefit from complementary fusion. The mismatch settings form \textbf{incongruent retrieval}, where query and gallery are drawn from different modality subsets.
Congruent retrieval primarily benefits from preserving modality-complementary cues, whereas incongruent retrieval places greater emphasis on cross-modal identity consistency. These requirements are not mutually exclusive: shared modalities can still provide discriminative cues in incongruent retrieval. Yet applying uniform alignment may force a trade-off between the two priorities.
As shown in Fig.~\ref{fig:sacrifice-curve}, increasing the strength of the tested cross-modal alignment loss degrades congruent retrieval, while incongruent retrieval improves only within a narrow range before plateauing. This empirical trade-off motivates optimizing the two representation roles separately.

In this work, we propose \textbf{C}ongruent--\textbf{I}ncongruent \textbf{P}artitioning and \textbf{A}lignment for \textbf{I}dentity \textbf{R}etrieval (CIPAIR), a unified framework that addresses this trade-off through objective-specific representation partitioning rather than strict decoupling.
CIPAIR learns a congruent token (C-Token) emphasizing modality-complementary discrimination and an incongruent token (I-Token) emphasizing cross-modal identity consistency. Unlike orthogonal decoupling, this partition imposes no explicit non-overlap constraint, allowing both tokens to retain useful identity cues. It is optimized at three complementary scales. At the global scale, Congruent-Incongruent Centroid Alignment (CICA) applies distinct supervision and aligns I-Token identity centroids across modalities. At the local scale, Incongruent-Calibrated Fine-Grained Aggregation (IFA) uses I-Token-calibrated differential attention to enrich congruent retrieval. At the semantic scale, Inference-Free Text-Prior Alignment (ITA) guides I-Tokens using text priors during training, with no text-related inference overhead. As shown in Fig.~\ref{fig:1}, CIPAIR achieves the highest incongruent performance on RGBNT100 and reduces the congruent-incongruent gap to 21.8$\%$ mAP, improving cross-modal reliability while retaining strong congruent performance.

The contributions of this work are summarized as follows:
\begin{itemize}
\item We recast Any-to-Any multimodal ReID into \textbf{congruent} and \textbf{incongruent} retrieval regimes, revealing their different priorities and the empirical trade-off between fusion and cross-modal alignment.

\item We propose \textbf{CIPAIR}, which specializes C- and I-Tokens through retrieval-oriented objectives without enforcing strict feature decoupling, using CICA, IFA, and ITA at global, local, and semantic scales.

\item Extensive experiments on four benchmarks show leading performance among evaluated methods, with the largest gains under incongruent retrieval and a reduced congruent-incongruent gap.
\end{itemize}

\begin{figure*}[t]
    \centering
    \includegraphics[width=1 \textwidth]{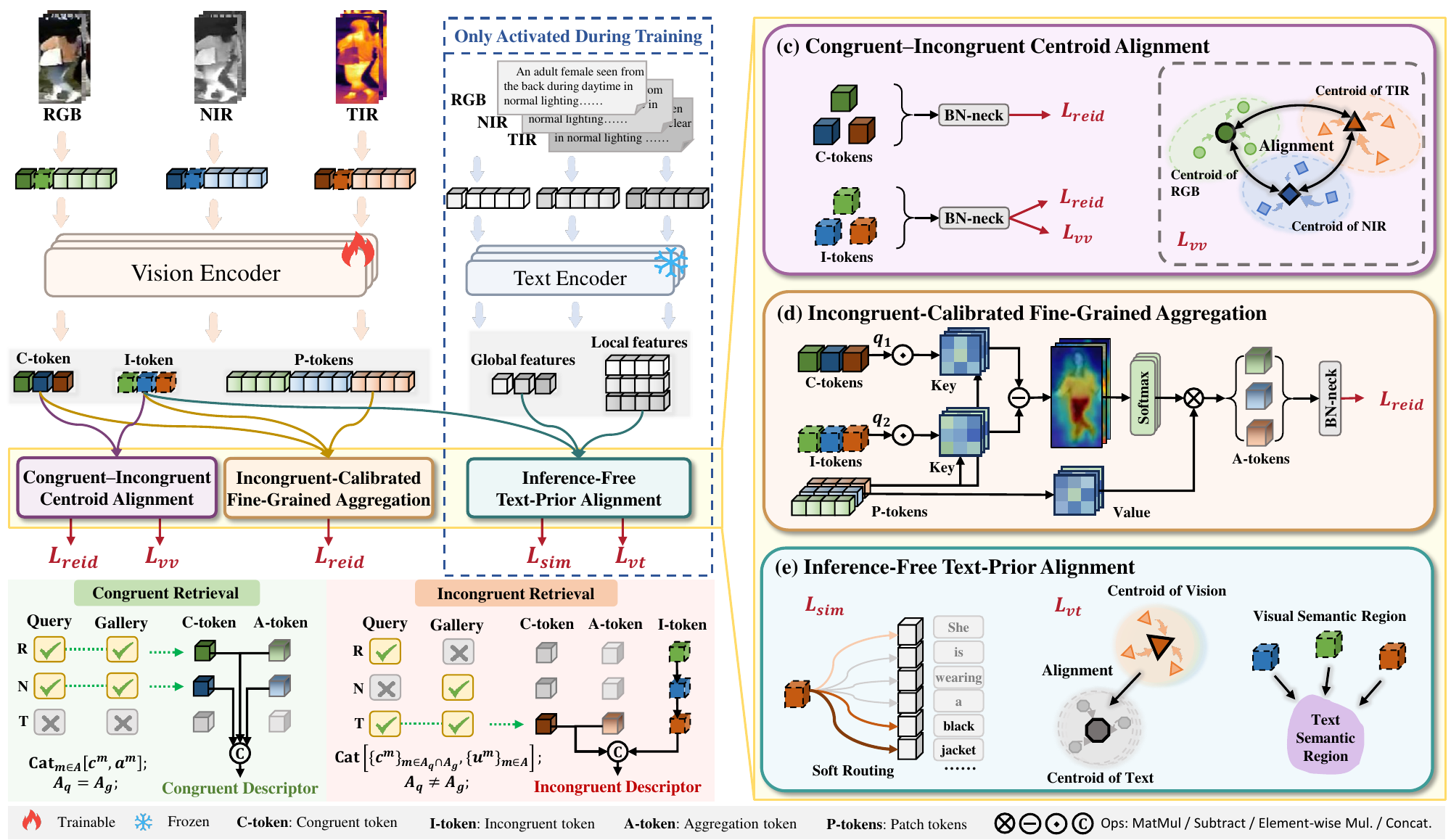}
    \caption{
    Overview of CIPAIR. A shared vision Transformer encodes each modality into congruent tokens (C-Tokens), incongruent tokens (I-Tokens) and patch tokens (P-Tokens).
    CICA aligns I-Token identity centroids across modalities without enforcing token orthogonality. IFA uses I-Token-calibrated differential attention to emphasize fine-grained cues. ITA introduces training-only text guidance for I-Tokens with no text-related inference overhead.
    }
    \label{fig:overview}
\end{figure*}

\section{Related Work}

\subsection{Multimodal ReID with Congruent Modalities}

Multimodal object ReID improves identity discrimination by exploiting complementary cues from heterogeneous spectra, including RGB, NIR, and TIR. Early methods are primarily developed under complete observations, where both query and gallery samples contain all modalities, and establish the basic fusion paradigm through multimodal complementarity~\cite{li2020multi,zheng2021robust,wang2022interact}. Recent methods further enhance this paradigm with token interaction, hierarchical aggregation, prompting, parameter-efficient tuning, semantic guidance, and global-local alignment~\cite{zhang2024magic,wang2024heterogeneous,wang2025mambapro,zhang2025prompt,Wang2024DeMoDF,wang2025idea,liu2026signal,li2026peft}. CoT-ReID~\cite{Gao2026ChainofThoughtGM} further exploits hierarchical textual reasoning to guide multimodal representation learning. These methods mainly focus on stronger complementary representation learning when complete modalities are available.

Another line studies missing-modality retrieval, where part of the modality inputs is unavailable~\cite{zheng2023dynamic,wang2024top}. Miss-ReID~\cite{Xi2025MissReIDDR}, for example, uses vision-language knowledge transfer to compensate for missing modalities during training and inference. Such methods primarily address incomplete observations rather than arbitrary mismatched query--gallery modality configurations.

\subsection{Multimodal ReID with Incongruent Modalities}

Modality-incongruent retrieval requires matching query and gallery samples with different modality compositions. Visible-infrared ReID~\cite{ling2023cross,kim2023partmix,zhang2023diverse,ren2024implicit} studies a representative two-modality case between visible and infrared images. Vision-language priors~\cite{yan2023clip,hu2024empowering,dong2024embedding} have also been introduced to improve ReID representation learning and cross-modal alignment. 
These studies provide useful cross-modal insights, but do not cover arbitrary single- and multi-modality configurations on both sides.

MODAL~\cite{huang2026modalmultimodalobjectreid} further considers modality-mismatched retrieval through structured sparse decoupling and modality-aware subspace activation. MDReID~\cite{feng2026mdreid} is the closest work to ours, explicitly decoupling modality-shared and modality-specific representations through a representation orthogonality loss and a knowledge discrepancy loss. While this promotes distinct factors, enforcing orthogonality may restrict discriminative information useful to both. In contrast, CIPAIR partitions representations by their retrieval objectives without forcing them to be mutually exclusive, seeking to retain modality-dependent discrimination alongside cross-modal consistency.

\section{Methodology}

We propose CIPAIR, a unified framework for Any-to-Any multimodal object ReID that partitions identity representations into congruent and incongruent tokens with different optimization priorities, rather than explicitly disentangling them into orthogonal factors.
The overview of CIPAIR is illustrated in Fig.~\ref{fig:overview}. At the global scale, Congruent-Incongruent Centroid Alignment (CICA) aligns I-Token identity centroids across modalities. At the local scale, Incongruent-Calibrated Fine-Grained Aggregation (IFA) uses I-Token-calibrated patch aggregation to emphasize discriminative details for congruent retrieval. At the semantic scale, Inference-Free Text-Prior Alignment (ITA) guides I-Tokens using textual priors during training, introducing no text-related inference overhead.

\subsection{Feature Extraction and Representation.}
Let $\mathcal{M}=\{r,n,t\}$ denote the RGB, NIR, and TIR modality. For each image $\bm{x}_i^m$ of modality $m \in \mathcal{M}$ with identity label $y_i$, a weight-shared visual encoder $\mathcal{E}_v(\cdot)$ produces three distinct representations: a congruent token (C-Token) $\bm{c}_i^m\in\mathbb{R}^{d}$, an incongruent token (I-Token) $\bm{u}_i^m\in\mathbb{R}^{d}$, and $K$ patch tokens (P-Token) $\mathbf{P}_i^m\in\mathbb{R}^{K\times d}$:
\begin{equation}
[\bm{c}_i^m,\bm{u}_i^m,\mathbf{P}_i^m]=\mathcal{E}_v(x_i^m),
\end{equation}
where $d$ is the feature dimension. 

This partition responds to the different optimization priorities of congruent and incongruent retrieval without assuming that their identity cues are disjoint.
The C-Token $\bm{c}_i^m$ is encouraged to preserve modality-complementary discrimination, while the I-Token $\bm{u}_i^m$ is encouraged to improve cross-modal identity consistency. Both retain identity supervision, and no explicit orthogonality or independence constraint is imposed. The P-Tokens $\mathbf{P}_i^m$ retain local spatial representations.

During training, each image $\bm{x}_i^m$ is further accompanied by a text description $S_i^m$. A frozen text encoder $\mathcal{E}_t(\cdot)$ extracts a global text feature $\bm{z}_i^m\in\mathbb{R}^{d}$ and $L$ token-level text features $\mathbf{Z}_i^m\in\mathbb{R}^{L\times d}$:
\begin{equation}\label{eq:text}
[\bm{z}_i^m,\mathbf{Z}_i^m]=\mathcal{E}_t(S_i^m),\qquad \mathbf{Z}_i^m=[\bm{z}_{i,1}^m,\ldots,\bm{z}_{i,L}^m].
\end{equation}

Notice that $\mathcal{E}_t(\cdot)$ acts exclusively as a training-time regularizer and is completely discarded during inference.

\subsection{Congruent-Incongruent Centroid Alignment}

The CICA instantiates the partition at the global identity scale.
Both token types receive identity classification and metric-learning supervision, while only I-Tokens are additionally subject to cross-modal centroid alignment.

\subsubsection{Incongruent Centroid Alignment.}

Within a mini-batch, the I-Token centroid of identity $y$ in modality $m$ is computed as $\bm{\mu}_y^m=\operatorname{Norm}\!\Big(\tfrac{1}{|\mathcal{B}_y^m|}\textstyle\sum_{i\in\mathcal{B}_y^m}\bm{u}_i^m\Big)$,
where $\mathcal{B}_y^m$ denotes the set of samples of identity $y$ in modality $m$, and $\operatorname{Norm}(\cdot)$ denotes $\ell_2$ normalization. 
Let $\mathcal{U}^m=\{\bm{\mu}_y^m\}_y$ be the centroid set of modality $m$, and $\mathcal{P}=\{(m,m'):m,m'\in\mathcal{M},\,m\neq m'\}$ be the set of ordered modality pairs. 

We aim to pull same-identity centroids together across modalities while pushing different identities apart. The visual-visual centroid alignment loss is defined as:
\begin{equation}
    \mathcal{L}_{\mathrm{vv}}=\frac{1}{|\mathcal{P}|}\sum_{(m,m')\in\mathcal{P}}\ell(\mathcal{U}^m,\mathcal{U}^{m'};\mathcal{Y}_{m,m'}),
\end{equation}
where $\mathcal{Y}_{m,m'}=\{\,y:|\mathcal{B}_y^m|>0,\ |\mathcal{B}_y^{m'}|>0\,\}$ denotes the identities observed in both modalities,
and the identity-level contrastive loss is defined as:
\begin{equation}\label{eq:infonce}
    \ell(\mathcal{P}_y,\mathcal{P}_y^{'};\mathcal{Y})=-\frac{1}{|\mathcal{Y}|}\sum_{y\in\mathcal{Y}}\log\frac{\exp\!\big(s(\bm{p}_y,\bm{p}'_y)/\tau\big)}{\sum_{y'\in\mathcal{Y}}\exp\!\big(s(\bm{p}_y,\bm{p}'_{y'})/\tau\big)},
\end{equation}
where $s(\cdot,\cdot)$ is cosine similarity and $\tau$ is a temperature, $\mathcal{Y}$ is the identity set, $\mathcal{P}_y=\{\bm{p}_y\}$ and $\mathcal{P}_y^{'}=\{\bm{p}'_y\}$. 

Centroid alignment compares identity-level means rather than individual cross-modal samples, encouraging identity consistency without directly constraining their intra-identity variation. 

\subsubsection{CICA Objective.}
The overall CICA objective combines the visual-visual centroid alignment loss with two token-level ReID losses:
\begin{equation}
\mathcal{L}_{\mathrm{CICA}}=\lambda_{\mathrm{vv}}\,\mathcal{L}_{\mathrm{vv}} + \mathcal{L}_{\mathrm{reid}}(\bm{f}^{\mathrm{C}})+\mathcal{L}_{\mathrm{reid}}(\bm{f}^{\mathrm{I}}),
\end{equation}
where $\lambda_{\mathrm{vv}}$ controls the strength of centroid alignment, $\bm{f}_i^{\mathrm{C}}=\operatorname{Cat}_{m\in\mathcal{M}}\!\big(\bm{c}_i^m\big)$, $\bm{f}_i^{\mathrm{I}}=\operatorname{Cat}_{m\in\mathcal{M}}\!\big(\bm{u}_i^m\big)$ denotes the concatenated C-Tokens and I-Tokens, and the ReID loss is:
\begin{equation}
\mathcal{L}_{\mathrm{reid}}(\bm{f})=\lambda_{\mathrm{ce}}\,\mathcal{L}_{\mathrm{ce}}\!\big(\operatorname{cls}(\operatorname{BN}(\bm{f})),y\big)+\lambda_{\mathrm{tri}}\,\mathcal{L}_{\mathrm{tri}}(\bm{f},y),
\end{equation}
where $\mathcal{L}_{\mathrm{ce}}$ is the label-smoothed cross-entropy loss, $\mathcal{L}_{\mathrm{tri}}$ is the triplet loss~\cite{hermans2017defense}, $\operatorname{BN}(\cdot)$ and $\operatorname{cls}(\cdot)$ denote the BN-Neck and classifier, respectively.

\subsection{Incongruent-Calibrated Fine-Grained Aggregation}

While CICA addresses the fusion-alignment trade-off globally, compact C-Tokens may miss fine-grained cues useful for congruent retrieval. IFA introduces differential patch aggregation: the I-Token serves as a calibration reference for C-Token attention, encouraging the model to emphasize local responses beyond those highlighted by the cross-modally aligned query. 

\subsubsection{IFA Differential Aggregation.}
For modality $m$, the C-Token and I-Token serve as an aggregation query and a calibration query, respectively, with keys and values projected from P-Tokens:
\begin{equation}
    \begin{aligned}
        \bm{q}_i^m&=\bm{c}_i^m\mathbf{W}_c,\quad & \bar{\bm{q}}_i^m&=\bm{u}_i^m\mathbf{W}_u,\\
        \mathbf{K}_i^m&=\mathbf{P}_i^m\mathbf{W}_k,\quad & \mathbf{V}_i^m&=\mathbf{P}_i^m\mathbf{W}_v.
    \end{aligned}
\end{equation}

A differential attention map $\mathbf{A}_i^m$ then aggregates the patches by subtracting the calibration response from the congruent response, yielding the aggregation token $\bm{a}_i^m$:
\begin{equation}
    \begin{aligned}
        \mathbf{A}_i^m&=\operatorname{softmax}\!\Big(\tfrac{\bm{q}_i^m\mathbf{K}_i^{m\top}}{\sqrt{d_h}}\Big)-\lambda_a\,\operatorname{softmax}\!\Big(\tfrac{\bar{\bm{q}}_i^m\mathbf{K}_i^{m\top}}{\sqrt{d_h}}\Big),\\
        \bm{a}_i^m&=\psi\!\big(\mathbf{A}_i^m\mathbf{V}_i^m\big),
    \end{aligned}
\end{equation}
where $d_h$ is the attention dimension, $\lambda_a$ is a learnable calibration coefficient, and $\psi(\cdot)$ is a lightweight projection.

The subtraction highlights differences between the two learned attention responses, encouraging aggregation of discriminative local details without assuming an exact decomposition into invariant and complementary components.

\subsubsection{IFA Objective.}
The aggregation tokens are concatenated across modalities and supervised by the ReID objective:
\begin{equation}
    \bm{f}_i^{\mathrm{A}}=\operatorname{Cat}_{m\in\mathcal{M}}\!\big(\bm{a}_i^m\big),\qquad \mathcal{L}_{\mathrm{IFA}}=\mathcal{L}_{\mathrm{reid}}(\bm{f}^{\mathrm{A}}).
\end{equation}

IFA thus complements global C-Tokens with locally aggregated cues for congruent retrieval, without adding an explicit separation constraint between C- and I-Tokens.

\subsection{Inference-Free Text-Prior Alignment}

Visual tokens encode identity semantics yet retain modality-specific appearance biases that hinder cross-modal comparison.
ITA uses a shared textual embedding space to guide I-Tokens during training. Although image descriptions may contain modality-dependent attributes, their identity-related semantics provide an additional reference for cross-modal consistency; the text encoder is discarded at inference.

\noindent\textbf{Identity-level text guidance.}
At the identity level, each visual centroid is anchored to its textual counterpart.
The text centroid of identity $y$ in modality $m$ is $\bm{\nu}_y^m=\operatorname{Norm}\!\Big(\tfrac{1}{|\mathcal{B}_y^m|}\textstyle\sum_{i\in\mathcal{B}_y^m}\bm{z}_i^m\Big)$.
Identity-level centroids can reduce sensitivity to noise in individual generated descriptions.
Let $\mathcal{V}^m=\{\bm{\nu}_y^m\}_y$ be the text centroid set. The visual-text centroid alignment loss is defined as:
\begin{equation}
    \mathcal{L}_{\text{vt}} = \frac{1}{2|\mathcal{M}|} 
    \sum_{m \in \mathcal{M}} \left[ 
    \ell(\mathcal{U}^m, \mathcal{V}^m; \mathcal{Y}_m) + 
    \ell(\mathcal{V}^m, \mathcal{U}^m; \mathcal{Y}_m) 
    \right].
\end{equation}
where $\mathcal{Y}_m$ denotes the identities observed in modality $m$ within the mini-batch.

Centroid-level visual-text alignment  avoids enforcing rigid instance-wise image-text matching that the modal gap would render unreliable.

\subsubsection{Token-level text guidance.}
At the token level, each I-Token is softly routed to its most relevant text tokens.
For an I-Token $\bm{u}_i^m$ and a text token $\bm{z}_{i,\ell}^m$, we compute a cosine cost and a soft assignment over the $L$ text tokens:
\begin{equation}
    d_{i,\ell}^m=1-s(\bm{u}_i^m,\bm{z}_{i,\ell}^m),\quad \pi_{i,\ell}^m=\frac{\exp(-d_{i,\ell}^m/\varepsilon)}{\sum_{k=1}^{L}\exp(-d_{i,k}^m/\varepsilon)},
\end{equation}
where $\varepsilon$ controls the assignment smoothness. 
The resulting routing cost over a batch of $B$ samples is:
\begin{equation}
    \mathcal{L}_{\mathrm{sim}}=\frac{1}{|\mathcal{M}|\,B}\sum_{m\in\mathcal{M}}\sum_{i=1}^{B}\sum_{\ell=1}^{L}\pi_{i,\ell}^m\,d_{i,\ell}^m.
\end{equation}

\subsubsection{ITA Objective.}
The ITA objective combines the global level visual-text centroid alignment loss and the local level fine-grained supervision.
\begin{equation}
    \mathcal{L}_{\mathrm{ITA}}=\lambda_{\mathrm{vt}}\,\mathcal{L}_{\mathrm{vt}}+\lambda_{\mathrm{sim}}\,\mathcal{L}_{\mathrm{sim}},
\end{equation}
where $\lambda_{\mathrm{vt}}$ and $\lambda_{\mathrm{sim}}$ balance the two levels of text guidance.

\begin{table*}[t]
    \centering
    \renewcommand\arraystretch{1.0}
    \setlength\tabcolsep{3pt}
    \caption{
    Quantitative performance comparison of different methods on four benchmarks.
    ``Complete'' refers to the complete-modality setting, ``Missing Avg.'' and
    ``Mismatch Avg.'' denote the averages over all missing settings and all 42
    modality-mismatched settings, respectively.
    The congruent retrieval covers the complete and missing cases, whereas the
    incongruent retrieval corresponds to all mismatched cases.
    The best and second best results are indicated in bold and underlined,
    respectively.
    Superscripts indicate the backbone used:
    $^\dagger$ViT, $^\ddagger$CLIP, and $^\star$DINOv3.}
    \resizebox{0.85\textwidth}{!}
    {
    \begin{tabular}{c !{\vrule width 0.6pt} cccccccc !{\vrule width 0.6pt} cccccccc}
        \noalign{\hrule height 1pt}
        \multicolumn{1}{c!{\vrule width 0.6pt}}{\multirow{4}{*}{\textbf{Methods}}}
        & \multicolumn{8}{c!{\vrule width 0.6pt}}{\textbf{RGBNT201}}
        & \multicolumn{8}{c}{\textbf{RGBNT100}} \\
        \hhline{~|----|--|--|----|--|--}

        & \multicolumn{4}{c!{\vrule width 0.6pt}}{\textbf{Congruent}}
        & \multicolumn{2}{c!{\vrule width 0.6pt}}{\textbf{Incongruent}}
        & \multicolumn{2}{c!{\vrule width 0.6pt}}{\textbf{Overall}}
        & \multicolumn{4}{c!{\vrule width 0.6pt}}{\textbf{Congruent}}
        & \multicolumn{2}{c!{\vrule width 0.6pt}}{\textbf{Incongruent}}
        & \multicolumn{2}{c}{\textbf{Overall}} \\
        \hhline{~|----|--|~~|----|--|~~}

        & \multicolumn{2}{c}{\textbf{Complete}}
        & \multicolumn{2}{c!{\vrule width 0.6pt}}{\textbf{Missing Avg.}}
        & \multicolumn{2}{c!{\vrule width 0.6pt}}{\textbf{Mismatch Avg.}}
        & \multicolumn{2}{c!{\vrule width 0.6pt}}{\textbf{Avg.}}
        & \multicolumn{2}{c}{\textbf{Complete}}
        & \multicolumn{2}{c!{\vrule width 0.6pt}}{\textbf{Missing Avg.}}
        & \multicolumn{2}{c!{\vrule width 0.6pt}}{\textbf{Mismatch Avg.}}
        & \multicolumn{2}{c}{\textbf{Avg.}} \\

        & \textbf{\emph{m}AP} & \textbf{R-1}
        & \textbf{\emph{m}AP} & \multicolumn{1}{c!{\vrule width 0.6pt}}{\textbf{R-1}}
        & \textbf{\emph{m}AP} & \multicolumn{1}{c!{\vrule width 0.6pt}}{\textbf{R-1}}
        & \textbf{\emph{m}AP} & \multicolumn{1}{c!{\vrule width 0.6pt}}{\textbf{R-1}}
        & \textbf{\emph{m}AP} & \textbf{R-1}
        & \textbf{\emph{m}AP} & \multicolumn{1}{c!{\vrule width 0.6pt}}{\textbf{R-1}}
        & \textbf{\emph{m}AP} & \multicolumn{1}{c!{\vrule width 0.6pt}}{\textbf{R-1}}
        & \textbf{\emph{m}AP} & \textbf{R-1} \\
        \hhline{-|----|--|--|----|--|--}

        TOP-ReID$^\dagger$~\cite{wang2024top}
        & 72.3 & 76.6 & 44.4 & 45.5 & 26.8 & 25.8 & 42.6 & 43.4
        & 81.2 & 96.4 & 59.1 & 79.5 & 42.5 & 56.2 & 56.3 & 72.1 \\

        DeMo$^\ddagger$~\cite{Wang2024DeMoDF}
        & 79.0 & 82.3 & 50.7 & 50.8 & 31.4 & 29.3 & 48.1 & 47.9
        & 86.2 & 97.6 & 68.7 & 85.5 & 39.5 & 46.2 & 58.5 & 68.9 \\

        IDEA$^\ddagger$~\cite{wang2025idea}
        & 80.0 & 84.8 & 47.6 & 46.2 & 28.4 & 26.7 & 46.1 & 46.1
        & 87.2 & 96.5 & 68.0 & 83.3 & 38.3 & 44.3 & 58.0 & 67.1 \\

        PromptMA$^\ddagger$~\cite{zhang2025prompt}
        & 78.4 & 81.0 & 54.9 & 54.4 & 33.1 & 31.6 & 49.9 & 49.7
        & 85.2 & 96.9 & 67.1 & 84.1 & 40.0 & 48.1 & 58.1 & 69.3 \\

        Signal$^\ddagger$~\cite{liu2026signal}
        & 80.3 & 85.2 & 49.9 & 49.9 & 29.3 & 28.3 & 47.2 & 47.9
        & 86.3 & 97.6 & 68.8 & 85.4 & 37.2 & 43.9 & 57.4 & 67.7 \\

        PEFT-BoA$^\ddagger$~\cite{li2026peft}
        & \underline{82.7} & \underline{86.1}
        & 45.8 & 44.4 & 27.0 & 25.9 & 45.6 & 45.6
        & 85.1 & 97.8 & 60.2 & 78.3 & 33.7 & 40.9 & 53.2 & 64.5 \\

        MDReID$^\ddagger$~\cite{feng2026mdreid}
        & 82.1 & 85.2 & 54.4 & 54.8 & 35.5 & 33.8 & 51.9 & 51.9
        & 85.3 & 95.6 & 66.6 & 83.7 & 48.1 & 57.9 & 62.0 & 73.8 \\

        \textbf{CIPAIR}$^\ddagger$ (Ours)
        & \textbf{83.0} & 85.3
        & 55.1 & 54.5
        & \underline{41.7} & \underline{41.0}
        & 55.4 & 55.4
        & 87.8 & 96.9 & 71.2 & 85.4 & 57.7 & 70.2 & 68.6 & 80.7 \\

        \hhline{-|--------|--------}

        DINOv3$^\star$~\cite{simeoni2025dinov3}
        & 76.9 & 78.5 & 52.8 & 53.3 & 27.0 & 26.3 & 45.9 & 46.1
        & 87.9 & \underline{98.9}
        & \underline{77.2} & \underline{93.4}
        & 41.3 & 49.7 & 61.9 & 72.9 \\

        MDReID$^\star$~\cite{feng2026mdreid}
        & \underline{82.7} & 84.8
        & \underline{58.5} & \underline{58.4}
        & 40.4 & 39.4
        & \underline{55.5} & \underline{55.5}
        & \underline{90.4} & 98.8
        & 75.3 & 91.7
        & \underline{58.0} & \underline{71.3}
        & \underline{70.4} & \underline{83.3} \\

        \textbf{CIPAIR}$^\star$ (Ours)
        & \textbf{83.0}
        & \textbf{87.7}
        & \textbf{58.7}
        & \textbf{59.3}
        & \textbf{44.1}
        & \textbf{44.0}
        & \textbf{57.5}
        & \textbf{58.8}
        & \textbf{91.8}
        & \textbf{99.5}
        & \textbf{80.2}
        & \textbf{93.6}
        & \textbf{69.1}
        & \textbf{81.9}
        & \textbf{77.6}
        & \textbf{89.2} \\

        \noalign{\hrule height 1pt}

        \multicolumn{1}{c!{\vrule width 0.6pt}}{}
        & \multicolumn{8}{c!{\vrule width 0.6pt}}{\textbf{MSVR310}}
        & \multicolumn{8}{c}{\textbf{WMVEID863}} \\
        \hhline{~|--------|--------}

        TOP-ReID$^\dagger$~\cite{wang2024top}
        & 35.9 & 44.6 & 26.8 & 40.7 & 20.9 & 28.6 & 26.1 & 35.6
        & 65.2 & 73.1 & 48.6 & 52.3 & 27.2 & 28.6 & 42.1 & 45.7 \\

        DeMo$^\ddagger$~\cite{Wang2024DeMoDF}
        & 49.2 & 59.8 & 35.3 & 51.4 & 19.9 & 27.0 & 31.1 & 41.3
        & 69.5 & 76.9 & 59.2 & 64.2 & 31.9 & 31.9 & 48.1 & 51.2 \\

        IDEA$^\ddagger$~\cite{wang2025idea}
        & 47.2 & 64.8 & 34.4 & 50.4 & 18.0 & 23.5 & 29.4 & 40.6
        & 66.0 & 74.6 & 56.0 & 61.3 & 27.6 & 27.5 & 44.3 & 47.7 \\

        PromptMA$^\ddagger$~\cite{zhang2025prompt}
        & 55.2 & 64.5 & 44.9 & 60.9 & 27.1 & 34.2 & 38.6 & 48.5
        & 65.6 & 73.0 & 58.6 & 63.9 & 34.4 & 34.5 & 48.3 & 51.5 \\

        Signal$^\ddagger$~\cite{liu2026signal}
        & 53.2 & 72.4 & 40.7 & 58.8 & 21.3 & 29.7 & 34.1 & 47.7
        & 69.4 & 75.9 & 58.9 & 63.7 & 30.3 & 30.5 & 47.2 & 50.2 \\

        PEFT-BoA$^\ddagger$~\cite{li2026peft}
        & 57.4 & 74.5 & 44.5 & 60.1 & 15.4 & 20.3 & 33.2 & 43.8
        & 66.8 & 72.6 & 54.8 & 59.1 & 27.2 & 27.4 & 44.0 & 46.6 \\

        MDReID$^\ddagger$~\cite{feng2026mdreid}
        & 51.0 & 68.9 & 38.3 & 56.6 & 29.4 & 41.2 & 37.0 & 52.0
        & 68.1 & 76.3 & 58.5 & 63.8 & 39.6 & 41.5 & 51.5 & 55.8 \\

        \textbf{CIPAIR}$^\ddagger$ (Ours)
        & 55.6 & 70.7 & 43.6 & 60.2 & 39.0 & 53.6 & 44.3 & 59.5
        & 69.6 & 76.0 & 58.9 & 64.5 & 47.5 & 50.6 & 55.9 & 60.4 \\

        \hhline{-|--------|--------}

        DINOv3$^\star$~\cite{simeoni2025dinov3}
        & 68.1 & \underline{83.8}
        & \underline{58.8} & \textbf{77.2}
        & 30.5 & 43.1 & 47.0 & 61.8
        & 69.6 & 76.5 & 62.8 & 68.1 & 35.1 & 37.3 & 50.7 & 54.8 \\

        MDReID$^\star$~\cite{feng2026mdreid}
        & \underline{68.2} & 83.6
        & 55.7 & 73.7
        & \underline{47.1} & \underline{62.3}
        & \underline{54.5} & \underline{70.5}
        & \underline{72.0} & \underline{79.0}
        & \underline{66.4} & \underline{72.0}
        & \underline{48.6} & \underline{52.1}
        & \underline{58.9} & \underline{63.8} \\

        \textbf{CIPAIR}$^\star$ (Ours)
        & \textbf{71.4}
        & \textbf{83.9}
        & \textbf{61.0}
        & \underline{76.5}
        & \textbf{54.9}
        & \textbf{69.2}
        & \textbf{60.6}
        & \textbf{74.7}
        & \textbf{72.9}
        & \textbf{80.6}
        & \textbf{67.6}
        & \textbf{73.4}
        & \textbf{56.6}
        & \textbf{60.4}
        & \textbf{63.4}
        & \textbf{68.7} \\

        \noalign{\hrule height 1pt}
    \end{tabular}
    }
    \label{tab:1}
    \vspace{-0.5em}
\end{table*}

\subsection{Training and Inference}
\noindent\textbf{Training.}
CIPAIR is optimized end-to-end by summing the three module objectives:
\begin{equation}
\mathcal{L}_{\mathrm{total}}=\mathcal{L}_{\mathrm{CICA}}+\mathcal{L}_{\mathrm{IFA}}+\mathcal{L}_{\mathrm{ITA}}.
\end{equation}

\noindent\textbf{Inference.}
CIPAIR discards the text encoder and all alignment losses, and encodes only the available modalities $\mathcal{A}\subseteq\mathcal{M}$ without zero-filling missing ones. 

\textbf{(i) Congruent retrieval ($\mathcal{A}_q = \mathcal{A}_g$).} The descriptor concatenates the congruent token $\bm{c}^m$ and the aggregation token $\bm{a}^m$ of every available modality:
\begin{equation}
\bm{d}_{\mathrm{con}}(x)=\operatorname{Cat}_{m\in\mathcal{A}}\big[\bm{c}^m,\bm{a}^m\big].
\end{equation}

\textbf{(ii) Incongruent retrieval ($\mathcal{A}_q \neq \mathcal{A}_g$).}
CIPAIR omits aggregation tokens and retains C-Tokens only on shared modalities, where modality-dependent cues remain directly comparable:
\begin{equation}
\bm{d}_{\mathrm{inc}}(x)=\operatorname{Cat}\big[\,\{\bm{c}^m\}_{m\in\mathcal{A}_q\cap\mathcal{A}_g},\ \phi(\{\bm{u}^m\}_{m\in\mathcal{A}})\,\big],
\end{equation}
where $\phi$ keeps the I-Tokens individually when $|\mathcal{A}_q|=|\mathcal{A}_g|$. When the two sides expose different numbers of modalities, $\phi$ mean-pools the I-Token sequence of each side into a single modality-agnostic token,
\begin{equation}
\phi(\{\bm{u}^m\}_{m\in\mathcal{A}})=\frac{1}{|\mathcal{A}|}\sum_{m\in\mathcal{A}}\bm{u}^m,
\end{equation}
so that both descriptors share the same dimension without duplicating any token. This mean pooling is a dimensionality-matching choice rather than an assumption of independent modality evidence, and it assigns no privileged slot to any modality. All descriptors are $\ell_2$-normalized and compared using Euclidean distance. The pair-dependent selection reuses precomputed per-modality gallery features without re-encoding gallery images, although descriptor construction and distance computation remain query-dependent.

\begin{figure}[t]
    \centering
    \includegraphics[width=0.485\textwidth]{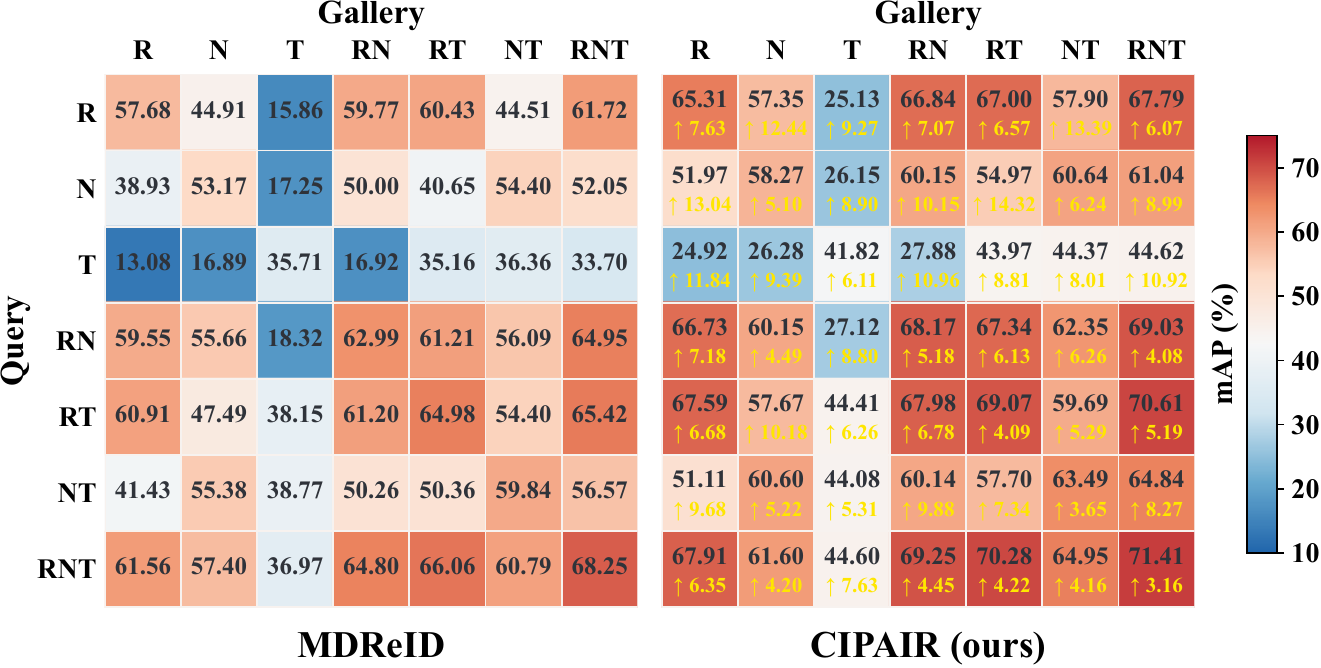}
    \caption{Heatmap comparison of MDReID and CIPAIR over all 49 query-gallery modality pairs on MSVR310 with DINOv3. Yellow arrows denote CIPAIR’s absolute gains.}
    \label{fig:7x7}
\end{figure}

\begin{figure*}[t]
    \centering
    \includegraphics[width=0.98\textwidth]{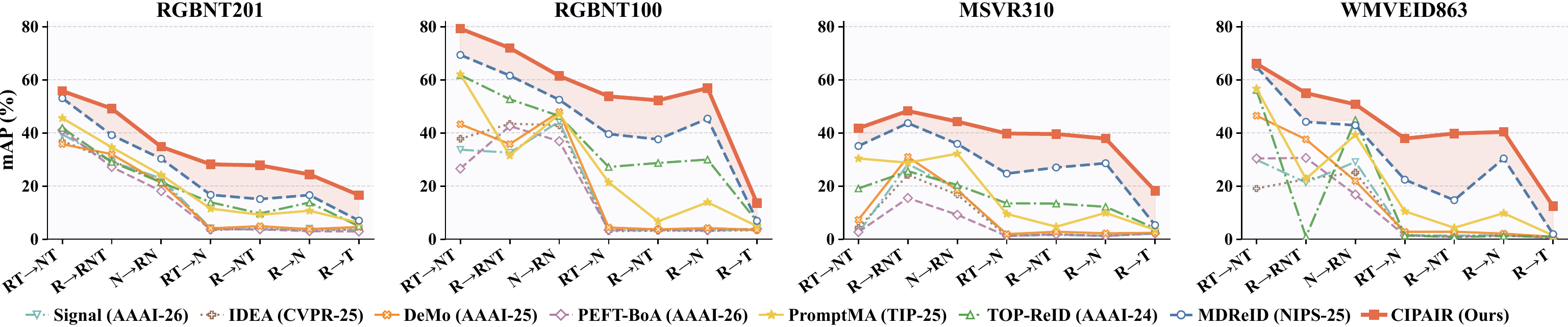}
    \caption{Quantitative comparison of different methods under seven representative incongruent scenarios across four benchmarks. 
    (Full detailed numerical results are provided in the supplementary appendix.)
    }
    \label{fig:mismatch-curves}
\end{figure*}

\begin{table}[t]
    \centering
    \scriptsize
    \renewcommand\arraystretch{1.05}
    \setlength\tabcolsep{2.4pt}

    \newcommand{\onehead}[1]{\begin{tabular}[c]{@{}c@{}}\textbf{#1}\end{tabular}}
    \newcommand{\twohead}[2]{\begin{tabular}[c]{@{}c@{}}\textbf{#1}\\[-0.3ex]\textbf{#2}\end{tabular}}
    \caption{Ablation study of core CIPAIR modules on RGBNT201 with DINOv3 backbone. Par., FLOPs, and Thr. denote extra parameters, computational cost, and relative inference throughput, respectively. 
    }
    \resizebox{1.0\linewidth}{!}{
    \begin{tabular}{@{}ccc!{\vrule width 0.5pt}cccc!{\vrule width 0.5pt}ccc@{}}
        \noalign{\hrule height 1pt}
        \multicolumn{3}{c!{\vrule width 0.5pt}}{\onehead{Components}}
        & \multicolumn{2}{c}{\twohead{Congruent}{Avg.}}
        & \multicolumn{2}{c!{\vrule width 0.5pt}}{\twohead{Incongruent}{Avg.}}
        & \onehead{Par.}
        & \onehead{FLOPs}
        & \onehead{Thr.} \\
        \cline{1-10}
        \textbf{CICA} & \textbf{IFA} & \textbf{ITA}
        & \textbf{\emph{m}AP} & \textbf{R-1}
        & \textbf{\emph{m}AP} & \textbf{R-1}
        & \textbf{(M)} & \textbf{(G)} & \textbf{($\times$)} \\
        \hline
        -- & -- & -- 
        & 65.0 & 65.9
        & 27.0 & 26.3
        & 0.00 & 0.00 & 1.00$\times$ \\
        
        \checkmark & -- & -- 
        & 66.5 & 67.9
        & 40.5 & 41.6
        & +${<}.01$ & +0.27 & 1.00$\times$ \\
        
        \checkmark & \checkmark & -- 
        & 70.0 & 71.7
        & 39.8 & 39.9
        & +3.93 & +0.67 & 0.98$\times$ \\
        
        \checkmark & \checkmark & \checkmark 
        & \textbf{70.9} & \textbf{73.5}
        & \textbf{44.1} & \textbf{44.0}
        & +3.93 & +0.67 & 0.98$\times$ \\
        \noalign{\hrule height 1pt}
    \end{tabular}}
    \label{tab:2}
    \vspace{-0.8em}
\end{table}

\begin{table}[t]
\centering
\renewcommand\arraystretch{1.06}
\footnotesize
\caption{Ablation of (a) IFA query designs for congruent retrieval
($\bm{c}$, $\bm{u}$, and $\bm{l}$ denote the C-Token, I-Token, and
learnable token, respectively) and (b) cross-modal alignment strategies
for incongruent retrieval on RGBNT201 w/ DINOv3.}
\begin{minipage}[t]{0.485\linewidth}
\centering
\begingroup
\setlength{\tabcolsep}{0pt}
\begin{tabular}{
@{}
>{\centering\arraybackslash}p{0.26\linewidth}
!{\vrule width 0.5pt}
>{\centering\arraybackslash}p{0.35\linewidth}
>{\centering\arraybackslash}p{0.35\linewidth}
@{}}
\noalign{\hrule height 1pt}
\multirow{2}{*}{\textbf{Query}}
&\multicolumn{2}{c@{}}{\textbf{Congruent Avg.}}\\
\cline{2-3}
&\textbf{\emph{m}AP}&\textbf{R-1}\\
\hline
$\bm{c}$&69.7&71.0\\
$\bm{c}-\bm{l}$&70.1&71.2\\
$\bm{c}+\bm{u}$&70.3&71.7\\
$\bm{c}-\bm{u}$&\textbf{70.9}&\textbf{73.5}\\
\noalign{\hrule height 1pt}
\end{tabular}
\endgroup

\vspace{0.25em}
\textbf{(a) IFA Query Design}
\end{minipage}
\hfill
\begin{minipage}[t]{0.485\linewidth}
\centering
\begingroup
\setlength{\tabcolsep}{0pt}
\begin{tabular}{
@{}
>{\centering\arraybackslash}p{0.34\linewidth}
!{\vrule width 0.5pt}
>{\centering\arraybackslash}p{0.31\linewidth}
>{\centering\arraybackslash}p{0.31\linewidth}
@{}}
\noalign{\hrule height 1pt}
\multirow{2}{*}{\textbf{Method}}
&\multicolumn{2}{c@{}}{\textbf{Incongruent Avg.}}\\
\cline{2-3}
&\textbf{\emph{m}AP}&\textbf{R-1}\\
\hline
Cosine&35.7&36.9\\
InfoNCE&36.1&36.0\\
ROL&36.2&36.6\\
CICA&\textbf{40.5}&\textbf{41.6}\\
\noalign{\hrule height 1pt}
\end{tabular}
\endgroup

\vspace{0.25em}
\textbf{(b) Alignment Objective}
\end{minipage}
\label{tab:3}
\vspace{-0.8em}
\end{table}

\begin{table}[t] \centering \footnotesize \renewcommand{\arraystretch}{1.06} \caption{ Inference-time ablation of token compositions on RGBNT201 with CLIP. $\bm{c}$, $\bm{u}$, and $\bm{a}$ denote the C-, I-, and A-Tokens; the subscript $\cap$ denotes query--gallery shared modalities, while $\mathrm{all}$ denotes all available modalities. 
} \begin{minipage}[t]{0.485\linewidth} \centering \begingroup \setlength{\tabcolsep}{0pt} \begin{tabular}{ @{} >{\centering\arraybackslash}p{0.34\linewidth} !{\vrule width 0.5pt} >{\centering\arraybackslash}p{0.31\linewidth} >{\centering\arraybackslash}p{0.31\linewidth} @{}} \noalign{\hrule height 1pt} \multirow{2}{*}{\textbf{Feature}} & \multicolumn{2}{c@{}}{ \makebox[0.62\linewidth][c]{\scriptsize\textbf{Congruent Avg.}} }\\ \cline{2-3} & \textbf{\emph{m}AP} & \textbf{R-1}\\ \hline $\bm{c}$ & 68.1 & 69.2\\ $\bm{a}$ & 68.7 & 69.7\\ $\bm{u}$ & 67.8 & 65.6\\ $\bm{c}+\bm{a}$ & \textbf{69.1} & \textbf{69.9}\\ $\bm{c}+\bm{a}+\bm{u}$ & 68.6 & 69.2\\ \noalign{\hrule height 1pt} \end{tabular} \endgroup \vspace{0.25em} \textbf{(a) Congruent Retrieval} \end{minipage} \hfill \begin{minipage}[t]{0.485\linewidth} \centering \begingroup \setlength{\tabcolsep}{0pt} \begin{tabular}{ @{} >{\centering\arraybackslash}p{0.44\linewidth} !{\vrule width 0.5pt} >{\centering\arraybackslash}p{0.26\linewidth} >{\centering\arraybackslash}p{0.26\linewidth} @{}} \noalign{\hrule height 1pt} \multirow{2}{*}{\textbf{Feature}} & \multicolumn{2}{c@{}}{ \makebox[0.52\linewidth][c]{\scriptsize\textbf{Incongruent Avg.}} }\\ \cline{2-3} & \textbf{\emph{m}AP} & \textbf{R-1}\\ \hline $\bm{u}$ & 40.5 & 39.6\\ $\bm{c}_{\mathrm{all}}$ & 25.2 & 24.2\\ $\bm{u}+\bm{c}_{\mathrm{all}}$ & 38.4 & 37.0\\ $\bm{u}+\bm{c}_{\cap}$ & \textbf{41.7} & \textbf{41.0}\\ $\bm{u}+\bm{c}_{\cap}+\bm{a}_{\cap}$ & \textbf{41.7} & \textbf{41.0}\\ \noalign{\hrule height 1pt} \end{tabular} \endgroup \vspace{0.25em} \textbf{(b) Incongruent Retrieval} \end{minipage}  \label{tab:token-inference-ablation} \vspace{-0.8em} \end{table}

\begin{figure*}[t]
    \centering
    \includegraphics[width=0.80\textwidth]{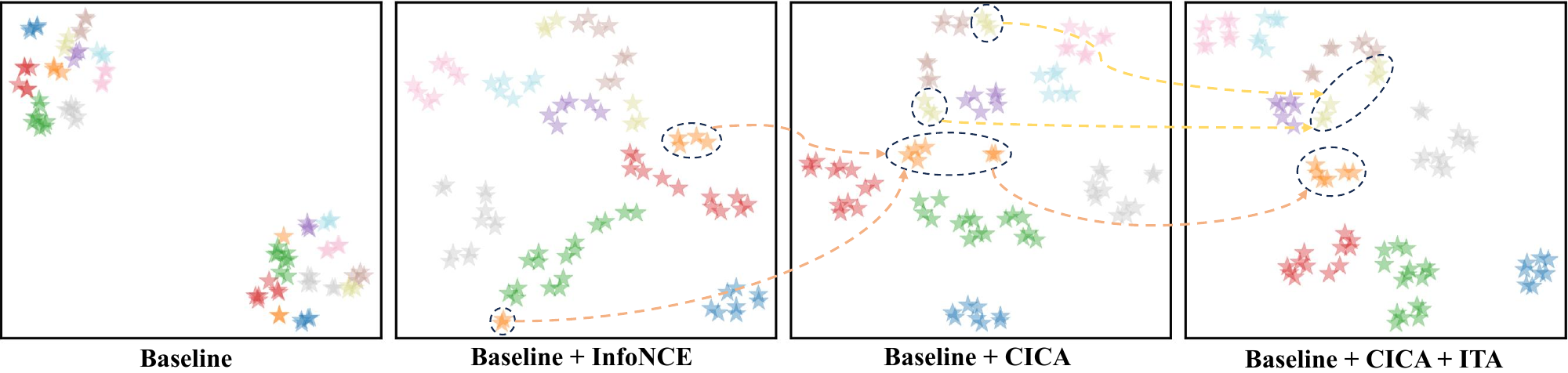}
    \caption{
    The t-SNE feature visualization for RGB-NIR incongruent retrieval on WMVEID863.
    From left to right: DINOv3 baseline, baseline with instance-level InfoNCE alignment, baseline with our CICA only, and baseline with CICA and ITA.}
    \label{fig:tsne_align}
\end{figure*}

\section{Experiments}
\noindent
In this section, we compare CIPAIR with methods evaluated under the same Any-to-Any protocol on four benchmarks, and analyze key modules, query design, alignment objectives, functional token roles, inference-time descriptor alignment, and feature distributions. The supplementary material further reports analysis on loss weight and parameter sensitivity, text-granularity, comparisons with visible-infrared ReID methods, and detailed results under representative incongruent settings.

\subsection{Datasets and Evaluation Protocols}
We conduct experiments on four multimodal object ReID datasets: the pedestrian dataset RGBNT201~\cite{zheng2021robust} and three vehicle datasets RGBNT100~\cite{li2020multi}, MSVR310~\cite{zheng2023cross}, and WMVEID863~\cite{zheng2025flare}. 
Following IDEA, we use MLLM-generated textual descriptions for RGBNT201, RGBNT100, and MSVR310, and generate descriptions for WMVEID863 using the same protocol.

We evaluate on both retrieval regimes:
\textbf{(i) Congruent retrieval}, where query and gallery 
share the same modality composition (including complete and missing settings). 
\textbf{(ii) Incongruent retrieval}, where query and gallery possess divergent modality configurations. We report average performance on all 42 mismatched settings.
We report Rank-$K$ accuracy ($K=1,5,10$) and mean Average Precision (mAP). All protocols follow prior works to ensure fair evaluation.

\subsection{Implementation Details}
\noindent CIPAIR is implemented in PyTorch. The visual encoder uses pretrained CLIP or DINOv3, while the text encoder uses pretrained CLIP. Images are resized to $256\times128$ for RGBNT201 and $128\times256$ for RGBNT100, MSVR310, and WMVEID863. We use random horizontal flipping, cropping, and erasing for augmentation. The model is optimized by Adam with an initial learning rate of $1\times10^{-5}$, using warm-up followed by cosine decay. The batch size is 64 with 8 images per identity for RGBNT201, MSVR310, and WMVEID863, and 128 with 16 images per identity for RGBNT100. The model is trained for 50 epochs on an NVIDIA RTX 4090 GPU. Main and ablation results are averaged over five random seeds.

\subsection{Comparison with State-of-the-Art Methods}

\paragraph{Multimodal object ReID.}
Among methods evaluated under the same Any-to-Any protocol, CIPAIR achieves the best Overall Avg. on all four benchmarks with both backbones (Table~\ref{tab:1}), where
$\mathrm{Overall}=\frac{1}{2}(\mathrm{Congruent}+\mathrm{Incongruent})$, $\mathrm{Congruent}=\frac{1}{2}(\mathrm{Complete}+\mathrm{Missing\ Avg.})$, and $\mathrm{Incongruent}=\mathrm{Mismatch\ Avg.}$. Gains are largest under mismatch: with CLIP, CIPAIR improves mAP over MDReID by 6.2--9.6 points across datasets; DINOv3 further achieves the best mismatch and overall results on all benchmarks. Figs.~\ref{fig:7x7} and~\ref{fig:mismatch-curves} show consistent gains, especially in disjoint cross-modal retrieval.

\paragraph{Mixed-gallery retrieval.}
Unlike fixed-gallery protocols, we evaluate heterogeneous galleries on RGBNT201 by assigning each sample one of seven modality states and ranking all samples jointly. Using raw Euclidean distances without score normalization, all methods degrade relative to fixed-gallery retrieval. Nevertheless, CIPAIR achieves 21.2–50.9\% mAP across query compositions, outperforming MDReID by 12.6–23.3 points and DINOv3 by 13.7–32.4 points (Table~\ref{tab:mixed-gallery}). These results demonstrate stronger robustness to heterogeneous gallery compositions.

\begin{table}[t]
    \centering
    \scriptsize
    \renewcommand\arraystretch{1.05}
    \setlength\tabcolsep{3.2pt}
    \providecommand{\pmstd}[1]{\scalebox{0.75}{$\pm$#1}}
    \caption{Mixed-gallery retrieval mAP (\%) on RGBNT201 with DINOv3 backbone. Gallery samples are independently assigned one of seven modality states and ranked jointly. Results are mean $\pm$ std over 10 identity- and camera-stratified random assignments.}
    \resizebox{1.0\linewidth}{!}{
    \begin{tabular}{@{}l!{\vrule width 0.5pt}ccccccc@{}}
        \noalign{\hrule height 1pt}
        \textbf{Method} & \textbf{R} & \textbf{N} & \textbf{T} & \textbf{RN} & \textbf{RT} & \textbf{NT} & \textbf{RNT} \\
        \hline
        DINOv3 & 9.3\pmstd{0.3} & 7.5\pmstd{0.3} & 9.6\pmstd{0.3} & 12.4\pmstd{0.4} & 14.5\pmstd{0.4} & 12.8\pmstd{0.3} & 20.6\pmstd{0.4} \\
        MDReID & 14.1\pmstd{0.3} & 8.6\pmstd{0.3} & 15.7\pmstd{0.3} & 18.8\pmstd{0.4} & 31.8\pmstd{0.5} & 17.1\pmstd{0.2} & 27.6\pmstd{0.5} \\
        CIPAIR & \textbf{26.8}\pmstd{0.3} & \textbf{21.2}\pmstd{0.4} & \textbf{28.7}\pmstd{0.4} & \textbf{34.9}\pmstd{0.5} & \textbf{46.9}\pmstd{0.4} & \textbf{39.6}\pmstd{0.3} & \textbf{50.9}\pmstd{0.4} \\
        \noalign{\hrule height 1pt}
    \end{tabular}}
    \label{tab:mixed-gallery}
    \vspace{-0.8em}
\end{table}

\subsection{Ablation Studies}

\paragraph{Effectiveness of Key Modules.}
Table~\ref{tab:2} reports the contribution of each component with the DINOv3 backbone. 
CICA yields the largest incongruent gain, improving the vanilla baseline from 27.0\% to 40.5\% mAP and from 26.3\% to 41.6\% Rank-1. This demonstrates the benefit of retrieval-oriented token partitioning combined with centroid-level alignment for cross-modal matching. IFA strengthens congruent retrieval, increasing congruent performance from 66.5\% to 70.0\% mAP when added to CICA. 
ITA further improves incongruent mAP from 39.8\% to 44.1\%, validating the benefit of training-time text priors. Combining all components achieves the best balanced overall average performance, improving the vanilla baseline from 45.9\% to 57.5\% overall mAP.

\paragraph{Effect of Differential Aggregation in IFA.}
Table~\ref{tab:3}(a) studies the query design in IFA. The proposed $\bm{c}-\bm{u}$ design achieves the best congruent performance, reaching 70.9\% mAP and 73.5\% Rank-1. In contrast, using only $\bm{c}$, subtracting a learnable token $\bm{l}$, or adding $\bm{u}$ yields inferior results. This supports using the incongruent token as a calibration reference, rather than attributing the gain to extra parameters or simple token fusion.

\paragraph{Effect of Centroid Alignment.}
Table~\ref{tab:3}(b) compares different cross-modal alignment objectives under incongruent retrieval. Cosine alignment and instance-level InfoNCE impose sample-wise constraints, while ROL~\cite{feng2026mdreid} explicitly regularizes feature orthogonality. In contrast, CICA aligns modality-wise identity centroids without enforcing orthogonality or sample-wise feature agreement. CICA achieves the best performance of 40.5\% mAP and 41.6\% Rank-1, supporting identity-level alignment for modality-incongruent retrieval.

\paragraph{Functional Roles of Partitioned Tokens.}
Table~\ref{tab:token-inference-ablation} varies only the inference descriptor while keeping the trained model fixed. For congruent retrieval, combining C- and A-Tokens performs best, indicating the value of joint global and local cues. For incongruent retrieval, I-Tokens outperform C-Tokens alone, while adding shared-modality C-Tokens further improves matching. Including all C-Tokens is less effective, and adding shared A-Tokens gives no further gain. These results support differentiated retrieval roles for the tokens without implying that their encoded information is strictly disjoint.

\paragraph{Feature Distributions under Incongruent Alignment.}
Fig.~\ref{fig:tsne_align} shows identity features under $R\to N$ retrieval. The baseline exhibits modality-biased sub-clusters, while InfoNCE narrows the modality gap but leaves identities fragmented. CICA produces more compact cross-modal clusters with clearer boundaries, and ITA further improves same-identity aggregation.

\begin{figure}[t]
    \centering
    \includegraphics[width=0.48\textwidth]{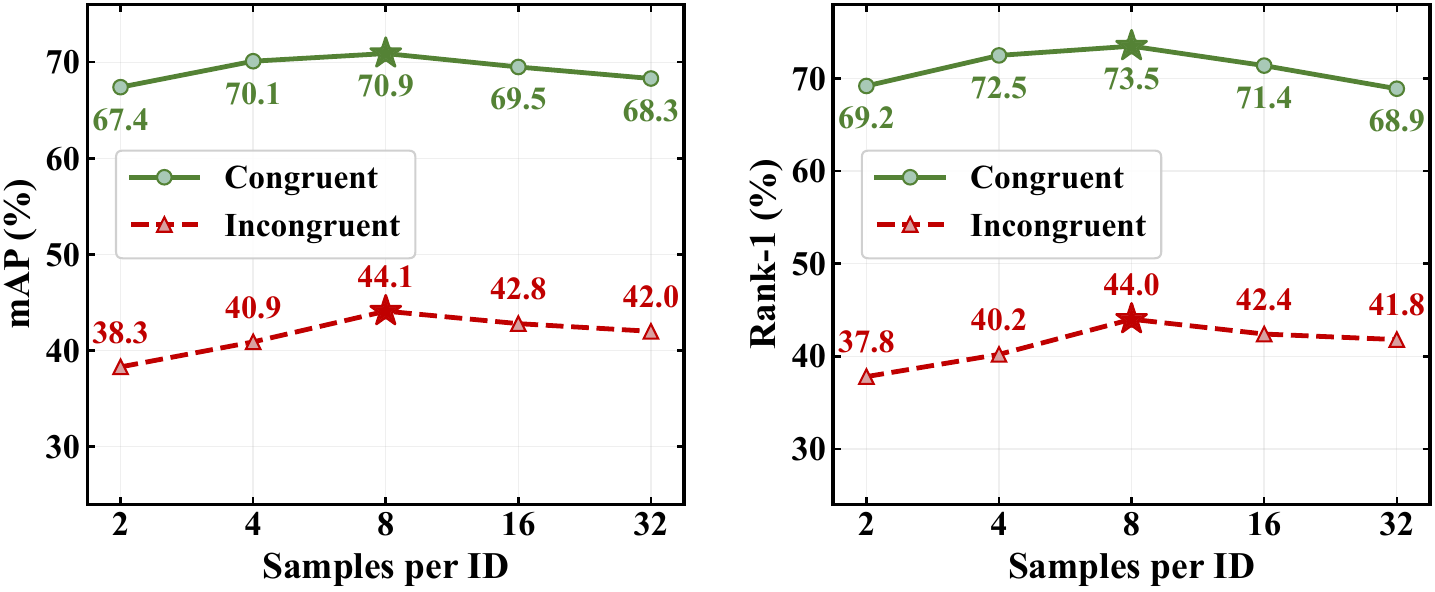}
    \caption{Sensitivity to the number of samples per identity in CICA under a fixed batch size. A moderate sampling ratio best balances identity-centroid reliability and batch-level identity diversity.}
    \label{fig:sample-sensitivity}
\end{figure}

\paragraph{Sensitivity to Samples per Identity in CICA.}
Fig.~\ref{fig:sample-sensitivity} examines the number of samples per identity used to construct centroids in $\mathcal{L}_{vv}$ under a fixed batch size. Using 8 samples achieves the best balance, yielding $70.9/73.5\%$ congruent mAP/Rank-1 and $44.1/44.0\%$ incongruent mAP/Rank-1. Too few samples provide less reliable centroid estimates, while too many reduce the number of distinct identities per batch and weaken inter-identity separation. This reflects a sampling trade-off rather than sensitivity to any particular modality configuration.

\section{Conclusion}
\noindent We proposed CIPAIR for Any-to-Any multimodal object ReID. Rather than strict decoupling, it partitions representations for the different priorities of congruent fusion and incongruent matching. CICA, IFA, and ITA promote cross-modal consistency while retaining discriminative modality cues, yielding reliable retrieval across four benchmarks. This makes CIPAIR a promising approach for practical retrieval systems with heterogeneous modality availability.

\clearpage

\nocite{*} 
{
    \small
    \bibliographystyle{ieeenat_fullname}
    \bibliography{main}
}

\end{document}